\documentclass[11pt]{article}

\usepackage[preprint]{acl}
\usepackage{times}
\usepackage{latexsym}
\usepackage[T1]{fontenc}
\usepackage[utf8]{inputenc}
\usepackage{microtype}
\usepackage{inconsolata}
\usepackage{amsmath}
\usepackage{amssymb}
\usepackage{amsthm}
\usepackage{booktabs}
\usepackage{graphicx}
\usepackage{xcolor}
\usepackage{enumitem}
\usepackage{xspace}
\usepackage{tikz}
\usetikzlibrary{arrows.meta,calc,positioning}
\usepackage{algorithm}
\usepackage{algpseudocode}

\newtheorem{proposition}{Proposition}
\newcommand{\method}{\textsc{Canopy}\xspace}
\newcommand{\Zlo}{Z^{\mathrm{lo}}}
\newcommand{\Zup}{Z^{\mathrm{up}}}

\title{Can Sparse Attention Prove What It Keeps? Coarse-to-Fine Mass Bounds
for Memory-Constrained Long-Context Inference}

\author{
Yuxuan Lin$^{1}$,
Haoran Huang$^{2}$,
Chaoyang Zhang$^{3}$,
Junjie Chen$^{1}$,
Siyuan Zhang$^{2}$\\
$^{1}$School of Computer Science, Fuzhou University\\
$^{2}$School of Informatics, Xiamen University\\
$^{3}$School of Mathematics and Computer Science, Fuzhou University
}

\begin{document}
\maketitle

\begin{abstract}
Dynamic hierarchical sparse attention makes long-context prefill affordable
on memory-constrained hardware by routing each query chunk to the key chunks
whose pooled representations score highest, but a pooled score can hide a
single decisive key, and a fixed token budget reveals nothing about how much
attention mass is discarded.  We present \method, which organizes keys into a
coarse-to-fine tree rooted at semantic chunks and bounds the attention mass
of each node from both sides with ball and channel-range sketches.  A
bound-guided search opens loose chunks down to kernel tiles and selects
tight ones.  \method runs in two modes: a budget mode at a fixed token cap,
and a certified mode that continues until every query provably retains a
target mass, tightened by the kernel's exact normalizers.  At a 12.5\% token cap, budget mode is the most accurate
fixed-budget method on LongBench and RULER for Llama-3.1-8B and Qwen2.5-3B,
improving RULER-48K by 1.3 points over DHSA, at a lower speedup ($1.48\times$
versus $1.74\times$).  Certified mode stays within 0.3 points of dense
attention with a per-row guarantee but needs 94\% of query--key pairs,
whereas the search path reaches the target at far lower density: the cost of
the guarantee lies in loose bounds.
\end{abstract}

\section{Introduction}

\begin{figure*}[t]
\centering
\resizebox{\textwidth}{!}{
\definecolor{cSel}{HTML}{6A2C82}
\definecolor{cAmb}{HTML}{C98B1A}
\definecolor{cPrn}{HTML}{D5D8DE}
\definecolor{cInk}{HTML}{1F2430}
\def\ftiny{\fontsize{7}{8}\selectfont}
\begin{tikzpicture}[
  font=\sffamily\scriptsize,
  >=Latex,
  head/.style={anchor=west, text=cInk, font=\sffamily\scriptsize\bfseries},
  note/.style={text=cInk!70, font=\sffamily\ftiny, align=center},
  badge/.style={circle, fill=cAmb, text=white, inner sep=0pt,
    minimum size=3.3mm, font=\sffamily\tiny\bfseries},
]
\def\w{0.36}   
\def\h{0.30}   
\newcommand{\nd}[6]{%
  \coordinate (#6-l) at ({(#1-1)*\w+0.02},#3);
  \coordinate (#6-r) at ({#2*\w-0.02},#3);
  \coordinate (#6) at ({(#1-1+#2)*\w/2},#3);
  \ifcase#4
    \fill[cPrn, rounded corners=1.5pt] ({(#1-1)*\w+0.02},{#3-\h}) rectangle ({#2*\w-0.02},{#3+\h});
    \node[text=cInk!60, font=\sffamily\ftiny] at (#6) {#5};
  \or
    \fill[cSel, rounded corners=1.5pt] ({(#1-1)*\w+0.02},{#3-\h}) rectangle ({#2*\w-0.02},{#3+\h});
    \node[text=white, font=\sffamily\ftiny\bfseries] at (#6) {#5};
  \or
    \draw[cSel, line width=0.8pt, rounded corners=1.5pt, fill=white]
      ({(#1-1)*\w+0.02},{#3-\h}) rectangle ({#2*\w-0.02},{#3+\h});
    \node[text=cSel, font=\sffamily\ftiny] at (#6) {#5};
  \fi}

\node[head] at (-2.0,0.75) {Coarse-to-fine key tree for one query block};
\node[note, anchor=east, align=right] at (-0.1,0) {semantic\\chunks};
\node[note, anchor=east, align=right] at (-0.1,-0.95) {halves};
\node[note, anchor=east, align=right] at (-0.1,-1.9) {tiles};

\nd{1}{1}{0}{1}{s}{sk}
\nd{2}{4}{0}{0}{[0.5, 2]}{c1}
\nd{5}{12}{0}{2}{$C_2$\ \ [3, 40]}{c2}
\nd{13}{18}{0}{0}{[0.5, 2]}{c3}
\nd{19}{28}{0}{1}{$C_4$\ \ [38, 52]}{c4}
\nd{29}{30}{0}{0}{}{c5}
\nd{31}{32}{0}{1}{local}{lo}
\nd{5}{8}{-0.95}{0}{[0.5, 2]}{c2a}
\nd{9}{12}{-0.95}{2}{[4, 30]}{c2b}
\nd{9}{9}{-1.9}{0}{}{t9}
\nd{10}{10}{-1.9}{1}{}{t10}
\nd{11}{11}{-1.9}{0}{}{t11}
\nd{12}{12}{-1.9}{0}{}{t12}
\node[note, text=cSel, anchor=north] at ($(t10)+(0,-0.32)$) {[6, 9]};
\foreach \p/\a/\b in {c2/c2a/c2b, c2b/t9/t12}
  \draw[cSel!60, line width=0.5pt] ($(\p)+(0,-\h)$) -- ($(\a)+(0,\h)$)
    ($(\p)+(0,-\h)$) -- ($(\b)+(0,\h)$);
\draw[cSel!60, line width=0.5pt] ($(c2b)+(0,-\h)$) -- ($(t10)+(0,\h)$)
  ($(c2b)+(0,-\h)$) -- ($(t11)+(0,\h)$);
\node[badge] at ($(c4-r)+(-0.05,\h)$) {1};
\node[badge] at ($(c2-r)+(-0.05,\h)$) {2};
\node[badge] at ($(c2b-r)+(-0.05,\h)$) {3};
\node[badge] at ($(t10)+(-0.5,-0.47)$) {4};
\draw[->, cInk!60, line width=0.5pt] (0,-2.65) -- ({32*\w},-2.65)
  node[midway, below, note] {key tiles 1--32 (64 tokens each)};
\node[note, anchor=south, text=cInk] at ({31*\w},0.38) {query block};
\draw[cInk!60, line width=0.4pt, ->] ({31*\w},0.42) -- ({31*\w},0.32);

\begin{scope}[shift={(-2.0,-3.3)}]
  \fill[cSel] (0,-0.07) rectangle (0.2,0.07);
  \node[note, anchor=west] at (0.25,0) {selected: computed exactly};
  \draw[cSel, line width=0.8pt] (3.6,-0.07) rectangle (3.8,0.07);
  \node[note, anchor=west] at (3.85,0) {refined into children};
  \fill[cPrn] (7.0,-0.07) rectangle (7.2,0.07);
  \node[note, anchor=west] at (7.25,0) {skipped: small upper bound};
  \node[badge] at (0.1,-0.42) {1};
  \node[note, anchor=west] at (0.25,-0.42) {search order};
  \node[note, anchor=west] at (3.6,-0.42) {[lo, up]: lower and upper bounds on the mass $Z_v$ of a node};
\end{scope}

\def\xb{14.3}
\def\yb{-2.3}
\def\sc{2.8}
\node[head] at (13.6,0.75) {Certified retained mass $\Lambda$};
\draw[cInk!40, line width=0.4pt] (\xb-0.2,\yb) -- (\xb+4.4,\yb);
\draw[cAmb, dashed, line width=0.7pt] (\xb-0.2,{\yb+0.8*\sc}) -- (\xb+4.4,{\yb+0.8*\sc});
\node[note, text=cAmb!90!black, anchor=east] at (\xb-0.22,{\yb+0.8*\sc}) {$\tau=0.80$};
\foreach \i/\v/\lab in {0/0.20/0, 1/0.57/1, 2/0.62/2, 3/0.76/3, 4/0.87/4} {
  \fill[cSel!75] ({\xb+0.6*\i},\yb) rectangle ({\xb+0.6*\i+0.38},{\yb+\v*\sc});
  \node[note, text=cInk] at ({\xb+0.6*\i+0.19},{\yb+\v*\sc+0.13}) {\v};
  \node[note] at ({\xb+0.6*\i+0.19},{\yb-0.15}) {\lab};
}
\fill[cAmb] ({\xb+3.3},\yb) rectangle ({\xb+3.68},{\yb+0.88*\sc});
\node[note, text=cInk] at ({\xb+3.49},{\yb+0.88*\sc+0.13}) {0.88};
\node[note] at ({\xb+3.49},{\yb-0.15}) {post};
\draw[cInk, line width=0.9pt] ({\xb+3.88},{\yb+0.93*\sc}) -- ({\xb+4.3},{\yb+0.93*\sc});
\node[note, text=cInk, anchor=south] at ({\xb+4.09},{\yb+0.93*\sc}) {true};
\node[note, text=cInk, anchor=north] at ({\xb+4.09},{\yb+0.93*\sc-0.02}) {0.93};
\node[note, anchor=north] at ({\xb+1.4},{\yb-0.32}) {search step};
\node[note, anchor=north west, align=left, text=cInk] at (13.6,-3.0)
  {Stops at step 4: 14 of 32 tiles computed.\\
   \emph{post}: tightened with the kernel's exact\\
   softmax normalizers.};

\begin{scope}[shift={(0,-4.75)}]
  \node[head] at (-2.0,0.45) {Decoding with an offloaded cache};
  \node[draw=cSel, line width=0.6pt, rounded corners=3pt, fill=cSel!6,
    align=center, font=\sffamily\ftiny, text=cInk, minimum height=0.55cm,
    anchor=west] (gpu) at (-2.0,-0.15) {GPU: node sketches (mean, radius, box) + tile cache};
  \node[draw=cInk!50, line width=0.6pt, rounded corners=3pt, fill=cPrn!40,
    align=center, font=\sffamily\ftiny, text=cInk, minimum height=0.55cm,
    anchor=west] (cpu) at (6.6,-0.15) {CPU: key--value tiles};
  \draw[->, line width=0.8pt, cAmb] (cpu.west) -- (gpu.east)
    node[midway, above, note, text=cAmb!90!black] {fetch selected tiles};
  \node[note, anchor=west, align=left, text=cInk] at ($(cpu.east)+(0.25,0)$)
    {the same search runs at every decoding step,\\with the exact query vector};
\end{scope}
\end{tikzpicture}}
\caption{Overview of \method on a toy query block, with mass bounds in
arbitrary units (Appendix~\ref{app:example}).  \textbf{Left:} keys form a
tree whose roots are semantic chunks and whose leaves are 64-token tiles;
each node carries bounds $[\mathrm{lo},\mathrm{up}]$ on the attention mass
$Z_v$ of its keys, valid for every query in the block.  The sink and local
tiles are always computed.  The search selects the tight, high-mass chunk
$C_4$ (step~1), refines the loose chunk $C_2$ and its second half (steps~2
and~3), and selects the single decisive tile inside it (step~4), which a
pooled chunk score would dilute.  \textbf{Right:} the certified lower bound
$\Lambda$ on retained mass rises with each step and passes the target
$\tau=0.80$ after step~4; the kernel's exact normalizers tighten it to 0.88,
against a true retained mass of 0.93.  \textbf{Bottom:} during decoding, the
same search runs over sketches kept on the GPU and fetches only the selected
tiles from CPU memory.}
\label{fig:overview}
\end{figure*}
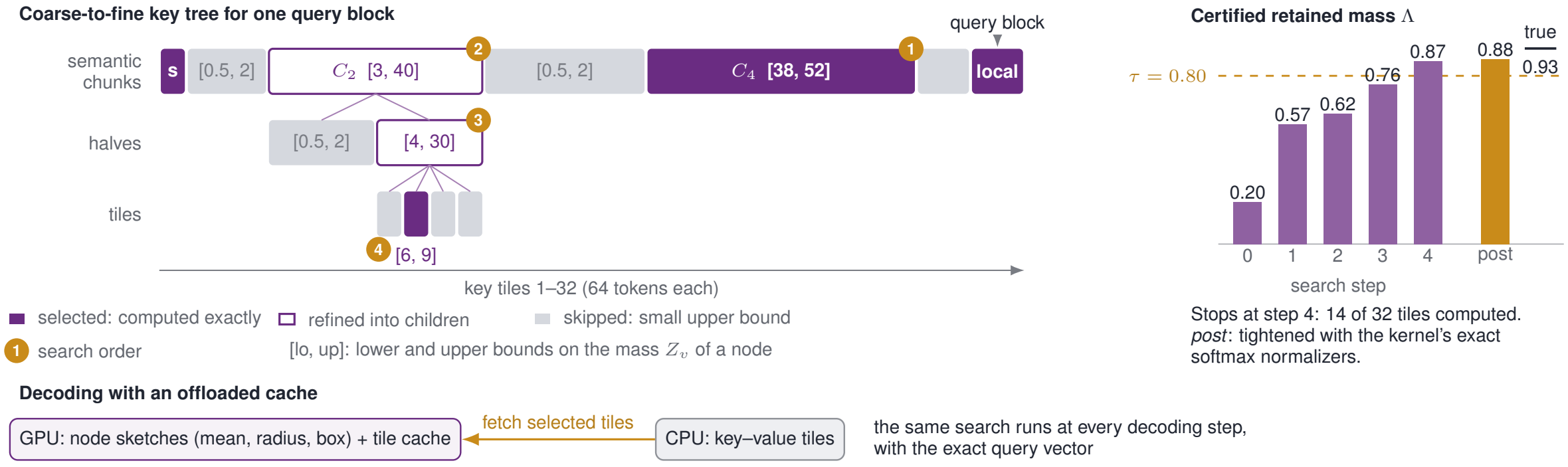

Long-context inference on memory-constrained hardware is limited by two
costs that grow with the context: the quadratic attention of the prefill
phase and the linear key--value cache of the decoding phase.  Exact kernels
such as FlashAttention \citep{dao2022flashattention,dao2024flashattention2}
reduce memory traffic but not the arithmetic of prefill, and they leave the
cache untouched.  On a single consumer GPU, either cost alone can exhaust
memory well before the context window of the model is reached.

Dynamic sparse attention attacks the prefill cost by computing only the
query--key pairs that are likely to matter.  MInference and block-sparse
attention select structured patterns or fixed-size blocks
\citep{jiang2024minference,hanlab2024blocksparse}.  DHSA instead predicts
content-aware chunk boundaries, scores chunk pairs with length-normalized
pooled queries and keys, and expands the highest-scoring key chunks into
tokens until a per-query budget is filled \citep{xionglong}.  Aligning chunks
with semantic structure is what lets DHSA keep near-dense accuracy at low
token density.

Three gaps remain in this design.  First, a pooled chunk score summarizes
many keys by one vector, so a chunk that contains a single decisive key, such
as a needle or a definition, can score low and be skipped.  Second, a fixed
token budget gives no indication of how much attention mass a query loses:
easy rows receive more keys than they need, diffuse rows fewer, and nothing
signals when the selection is inadequate.  Third, prefill sparsity does not
shrink the key--value cache, so decoding still stores and reads the full
context.

We present \method, which keeps the semantic chunks of DHSA as the roots of a
coarse-to-fine tree over keys and replaces point scores with
\emph{two-sided mass bounds} (Figure~\ref{fig:overview}).  Each node stores the
mean, radius, and channel range of its keys, which bound the attention mass
of the node for every query in a block from both sides.  A branch-and-bound
search refines nodes whose bounds are loose and selects nodes whose bounds
are tight.  Loose chunks are opened rather than skipped, so a decisive key
inside a low-scoring chunk is found at the tile level.  \method runs in two
modes.  In \emph{budget mode}, the search stops at a fixed token cap, as in
DHSA, and reports its certificate as a diagnostic.  In \emph{certified mode},
it continues until a lower bound on the retained mass of every query reaches
a target; the exact softmax normalizers of the sparse kernel sharpen this
certificate row by row, and rows that fall short are repaired by processing
additional tiles in the same online softmax.  During decoding, the tree
indexes a cache whose tiles live in CPU memory, so only sketches and a small
tile cache occupy the GPU.

In experiments on Llama-3.1-8B and Qwen2.5-3B, budget mode is the most
accurate fixed-budget method on LongBench and RULER, and it improves on DHSA
at every RULER length, at a lower speedup because of the search.  Certified
mode matches dense accuracy within 0.4 points and guarantees every row, but
at the target $\tau=0.80$ it computes almost all query--key pairs.  Measuring
true and certified mass along the search shows why: the search reaches the
target for most queries at a quarter of the keys, while the bounds certify
far less.  The posterior certificate closes much of this gap, and the
remaining looseness of the frontier bounds is the main obstacle to cheap
certified sparsity.

Our contributions are:
\begin{itemize}[leftmargin=*,nosep]
  \item \textbf{Bound-guided coarse-to-fine selection:} a key tree rooted at
  semantic chunks with two-sided mass bounds for whole query blocks, and a
  search that opens loose chunks down to kernel tiles, removing the dilution
  of pooled chunk scores.
  \item \textbf{Two operating modes:} a budget mode that is more accurate than
  prior fixed-budget methods at the same density, and a certified mode that
  guarantees a target retained mass for every query, with an a posteriori
  certificate and repair that continues the online softmax.
  \item \textbf{An account of certification cost:} measurements of true and
  certified mass along the search, which show that the selection is near
  the oracle and locate the cost of the guarantee in the looseness of the
  bounds.
  \item \textbf{Decoding with an offloaded cache:} the same tree selects tiles
  to fetch from CPU memory at each decoding step, with sketches costing
  about $1/b$ of the cache for tiles of $b$ tokens.
\end{itemize}

\section{Preliminaries}
\label{sec:prelim}

\paragraph{Attention mass.}
For one head with dimension $d$, query $q_i$ and key $k_j$ have score
$s_{ij}=q_i^\top k_j/\sqrt d$.  For a key set $A$, let
$Z_i(A)=\sum_{j\in A}e^{s_{ij}}$.  Query $i$ attends to the causal keys
$[i]=\{0,\dots,i\}$, and a sparse selection that keeps the keys $R_i\subseteq[i]$
retains the mass
\begin{equation}
  m_i(R_i)=\frac{Z_i(R_i)}{Z_i([i])}.
  \label{eq:mass}
\end{equation}
Restricting softmax to $R_i$ changes the output by at most $2(1-m_i)$ times
the largest value norm, so lower-bounding $m_i$ controls the error of every
row.

\paragraph{Blocks and tiles.}
Queries are processed in blocks $B$ of $b$ consecutive positions, and keys are
grouped into tiles of $b$ positions, the unit of the sparse kernel.  As in
DHSA, queries are partitioned regularly while keys are selected adaptively
\citep{xionglong}.  For a block $B$, the \emph{diagonal} tile contains the
block itself and is computed with the causal mask; all other selected keys
precede every query of the block.

\paragraph{Semantic chunks.}
A boundary predictor splits the key sequence into variable-length chunks
aligned with content shifts, such as paragraph or code-block boundaries.  We
use the predictor of DHSA unchanged, rounding boundaries to tile boundaries
\citep{xionglong}.

\section{\method}
\label{sec:method}

\subsection{A Coarse-to-Fine Key Tree}
\label{sec:tree}

For each key--value head, \method builds a tree whose roots are the semantic
chunks.  Each node is split into two halves aligned with tile boundaries
until it covers a single tile, which is a leaf.  A node $v$ covering keys
$K_v$ stores a \emph{sketch}: its size $n_v$, mean key $\mu_v$, radius
$r_v=\max_{j\in K_v}\lVert k_j-\mu_v\rVert_2$, and channel range
$[\alpha_v,\beta_v]$ with $\alpha_{v,c}=\min_jk_{j,c}$ and
$\beta_{v,c}=\max_jk_{j,c}$.  Sketches are computed bottom-up in one pass
per level.  A query block $B$ has the same kind of sketch over its queries,
with mean $\mu_B$, radius $r_B$, and range $[a_B,b_B]$; under grouped-query
attention, key sketches are shared by the query heads of a group.

\subsection{Two-Sided Mass Bounds}
\label{sec:bounds}

For every query $i\in B$ and key $j\in K_v$, write $q_i=\mu_B+x$ and
$k_j=\mu_v+y$ with $\lVert x\rVert\leq r_B$ and $\lVert y\rVert\leq r_v$.
Expanding the product and applying Cauchy--Schwarz gives
$|q_i^\top k_j-\mu_B^\top\mu_v|\leq\rho_v$ with
\begin{equation}
  \rho_v=\lVert\mu_B\rVert r_v+r_B\lVert\mu_v\rVert+r_Br_v .
  \label{eq:rho}
\end{equation}
The channel ranges give a second interval by interval arithmetic: each
product $q_{i,c}k_{j,c}$ lies between the smallest and largest of the four
corner products of $[a_{B,c},b_{B,c}]\times[\alpha_{v,c},\beta_{v,c}]$, and the
sum over channels bounds $q_i^\top k_j$.  \method intersects the two
intervals, and the interval of the parent, and scales by $1/\sqrt d$ to
obtain a score interval $[\ell_v,u_v]$ that contains $s_{ij}$ for all
$i\in B$, $j\in K_v$.  Consequently,
\begin{equation}
  \Zlo_v=n_ve^{\ell_v}\ \leq\ Z_i(K_v)\ \leq\ n_ve^{u_v}=\Zup_v
  \label{eq:zbounds}
\end{equation}
for every query of the block.  The ratio $\Zup_v/\Zlo_v=e^{u_v-\ell_v}$
shrinks as refinement reduces the radii, and all quantities are kept in the
log domain.

\subsection{Certified Branch-and-Bound Selection}
\label{sec:search}

The search maintains a partition of the keys that precede the block into a
set $S$ of selected nodes, computed exactly, and a frontier $U$ of unselected
nodes.  It certifies the lower bound
\begin{equation}
  \Lambda(S,U)=\frac{\Zlo(S)}{\Zlo(S)+\Zup(U)},
  \label{eq:lambda}
\end{equation}
with $\Zlo(S)=\sum_{v\in S}\Zlo_v$ and $\Zup(U)=\sum_{v\in U}\Zup_v$.
Initially, $S$ holds the sink tile and the $w$ local tiles before the block,
and $U$ holds the remaining roots, with the root that overlaps the local
window split so that local tiles are separate nodes.  Each step takes the
frontier node $v$ with the largest upper bound $\Zup_v$.  If $v$ is a leaf or
its bounds are tight, $u_v-\ell_v\leq\epsilon$, the search selects it;
otherwise it replaces $v$ by its children.  The search stops when
$\Lambda\geq\tau$ or when the selected keys reach a cap, beyond which the
block runs densely.  Algorithm~\ref{alg:canopy} summarizes the procedure.

The rule follows the mass: a chunk whose keys all score high is tight and is
selected whole, as $C_4$ in Figure~\ref{fig:overview}; a chunk that mixes one
strong key with many weak ones has a large radius, so it is loose and is
opened until the strong key is isolated in a tight tile.  A single target
$\tau$ thus yields different budgets for different heads, layers, and blocks.
In budget mode, the search stops at a token cap $k$ instead, which matches
fixed-budget deployments such as DHSA, and reports the certified $\Lambda$
as a diagnostic.

\begin{algorithm}[t]
\caption{\method for one query block $B$.}
\label{alg:canopy}
\small
\begin{algorithmic}[1]
\State $S\gets\{\text{sink},\text{local tiles}\}$;\ $U\gets$ remaining roots
\While{$\Lambda(S,U)<\tau$ \textbf{and} cost$(S)<$ cap}
  \State $v\gets\arg\max_{u\in U}\Zup_u$
  \If{$v$ is a leaf \textbf{or} $u_v-\ell_v\leq\epsilon$}
    \State move $v$ from $U$ to $S$
  \Else
    \State replace $v$ in $U$ by its children
  \EndIf
\EndWhile
\State Run the sparse kernel on $S$ and the diagonal tile
\State Compute $\Lambda_i$ for each row (Eq.~\ref{eq:post})
\While{$\min_i\Lambda_i<\tau$}
  \State Continue the search; process new tiles in the
  \Statex \hspace{\algorithmicindent} same online softmax; update $\Lambda_i$
\EndWhile
\end{algorithmic}
\end{algorithm}

\subsection{Certify and Repair}
\label{sec:repair}

The sparse kernel computes attention with an online softmax
\citep{milakov2018online,dao2024flashattention2}, so for each row it ends
with a running maximum $M_i$ and normalizer $L_i$, and the exact mass of the
processed keys is $Z_i(R_i)=L_ie^{M_i}$.  Replacing the block-level lower
bound by this exact value, and the block-level upper bounds of the frontier by
per-row bounds computed with $q_i$ itself, gives a sharper certificate for
each row:
\begin{equation}
  \Lambda_i=\frac{Z_i(R_i)}{Z_i(R_i)+\sum_{v\in U}n_ve^{u_{i,v}}},
  \label{eq:post}
\end{equation}
where $u_{i,v}$ is the smaller of $u_v$ and the upper score bound of node $v$
computed with $q_i$ in place of the block sketch.  If some row has
$\Lambda_i<\tau$, the search continues for the block, and only the newly
selected tiles are processed: the online softmax resumes from the stored
$(M_i,L_i)$ and output accumulator, so no attention is recomputed.  The
per-row bound costs $O(b\,|U|\,d)$, which is small when the frontier is much
smaller than the selected key set.

\subsection{Decoding with an Offloaded Cache}
\label{sec:decode}

The key--value cache dominates memory during long-context decoding.
\method keeps only the tree sketches, a tile cache, and the most recent tail
tile on the GPU, and stores all key--value tiles in pinned CPU memory.  At
each decoding step, the query is a single vector, so the bounds of
Section~\ref{sec:bounds} use $q$ directly and are tighter than block-level
bounds.  The search starts from the frontier of the previous step, which is
a valid partition, so consecutive steps reuse most of their refinement.  Selected
tiles that are not in the GPU cache are fetched per layer as soon as that
layer's selection finishes, and the cache evicts least recently used tiles.
New tokens fill the tail tile, which is always attended exactly; a full tail
tile is sketched and inserted as a leaf of the last root, or starts a new
root when the boundary predictor marks a chunk boundary.

\section{Analysis}
\label{sec:analysis}

\begin{proposition}[Soundness]
\label{prop:sound}
For every query $i$ of block $B$, the retained mass satisfies
$m_i(R_i)\geq\Lambda(S,U)$ and $m_i(R_i)\geq\Lambda_i$, where $R_i$ contains
the keys of $S$ and the causal keys of the diagonal tile.
\end{proposition}
\noindent
The certificate therefore holds for every row of the block, not only on
average, and it holds for any partition of the preceding keys into selected
and frontier nodes, including the partitions reused across decoding steps.

\begin{proposition}[Monotone search]
\label{prop:mono}
Refining a frontier node and selecting a frontier node each leave $\Lambda$
unchanged or larger.  The search terminates after at most twice the number
of tree nodes steps, and if it selects every leaf, then $\Lambda=1$.
\end{proposition}
\noindent
Termination at $\Lambda=1$ is the dense computation, so the target is always
reachable, and the cap only bounds the cost of reaching it.

\begin{proposition}[Tightness]
\label{prop:tight}
Let $W_S=\max_{v\in S}(u_v-\ell_v)$ and $W_U=\max_{v\in U}(u_v-\ell_v)$, and
let $\tilde m_i=Z_i(S)/(Z_i(S)+Z_i(U))$ be the true retained mass of query
$i$ over the preceding keys.  Then
\[
  \Lambda(S,U)\geq\frac{\tilde m_i}{\tilde m_i+(1-\tilde m_i)\,e^{W_S+W_U}},
\]
so the certified loss satisfies
$1-\Lambda\leq e^{W_S+W_U}(1-\tilde m_i)/\tilde m_i$.
\end{proposition}
\noindent
The certificate is loose only by a factor that depends on the score widths
of the nodes, and the a posteriori certificate of Equation~\ref{eq:post}
removes $W_S$ because the selected mass is exact.  Since
$u_v-\ell_v\leq2\rho_v/\sqrt d$ by Equation~\ref{eq:rho}, refinement tightens
the certificate exactly where the radii of the nodes are large.  Proofs are
in Appendix~\ref{app:proofs}.

\paragraph{Overhead and memory.}
Sketches add one pass over the keys per tree level, $O(Ld\log(c/b))$ for
context length $L$ and largest chunk $c$, and each search step costs $O(d)$
for the bounds and $O(\log|U|)$ for the priority queue.  A tree over $L/b$
tiles has fewer than $2L/b$ nodes, so storing $\mu_v$, $r_v$, and $n_v$ costs
fewer than $2(d+2)L/b$ values per head, against $2Ld$ for the cache; the
ratio is about $1/b$, or 1.6\% for $b=64$ and $d=128$.  Channel ranges add
$2d$ values per node and can be kept only at the upper levels of the tree,
where nodes are few.

\begin{table*}[t]
\centering
\small
\setlength{\tabcolsep}{4pt}
\begin{tabular}{@{}lcccccl@{}}
\toprule
Method & LongBench$\uparrow$ & RULER-48K$\uparrow$ & NIAH-100K$\uparrow$ &
Density (\%) & Speedup$\uparrow$ & Guarantee \\
\midrule
Dense FlashAttention-2 & 32.7 & 75.2 & 100.0 & 100.0 & $1.00\times$ & all mass \\
\midrule
Block-sparse attention & 27.9 & 43.1 & 58.0 & 12.5 & $\mathbf{2.05\times}$ & none \\
MInference & 28.4 & 64.2 & 90.0 & 12.5 & $1.92\times$ & none \\
DHSA & 31.8 & 71.5 & 99.0 & 12.5 & $1.74\times$ & none \\
Quest (prefill) & 30.9 & 68.2 & 98.0 & 12.5 & $1.55\times$ & none \\
\method, budget mode & 31.9 & 72.8 & 98.5 & 12.5 & $1.48\times$ & $\approx$1\% of units \\
\method, certified & \textbf{32.6} & \textbf{74.9} & \textbf{100.0} & 94.0 &
$0.74\times$ & every row $\geq0.80$ \\
\bottomrule
\end{tabular}
\caption{Prefill results on Llama-3.1-8B (4-bit): LongBench at its original
lengths, RULER at 48K tokens, and needle retrieval at 100K tokens.
Fixed-budget methods use a 12.5\% token cap; certified \method uses
$\tau=0.80$.  Density is the share of QK pairs computed, and speedup is
the TTFT speedup over FlashAttention-2 on RULER-48K.  Guarantee states which
retained-mass certificate a method provides.  Bold marks the best sparse
method in each column with a preferred direction.}
\label{tab:main}
\end{table*}

\section{Experiments}
\label{sec:experiments}

\subsection{Setup}
\label{sec:setup}

\paragraph{Models and hardware.}
We evaluate Llama-3.1-8B-Instruct \citep{dubey2024llama} with 4-bit weights
and Qwen2.5-3B-Instruct \citep{qwen2.5} in BF16 on a single RTX 3090 GPU with
24GB of memory, connected over PCIe 4.0 to 256GB of pinned CPU memory.
Unless stated otherwise, results are for Llama-3.1-8B.

\paragraph{Configuration.}
Tiles have 64 tokens, the target is $\tau=0.80$, and every block computes one
sink tile and two local tiles.  All fixed-budget methods, including budget
mode, use a 12.5\% token cap.

\paragraph{Benchmarks and baselines.}
For Llama-3.1-8B, we use LongBench at its original lengths
\citep{bai2023longbench}, RULER from 4K to 48K tokens \citep{hsiehruler}, and
needle-in-a-haystack retrieval at 100K tokens \citep{kamradt2023needle},
macro-averaged over needle depths and positions; for Qwen2.5-3B, we use
LongBench and RULER at 32K.  Prefill baselines are dense FlashAttention-2
\citep{dao2024flashattention2}, block-sparse attention
\citep{hanlab2024blocksparse}, MInference \citep{jiang2024minference}, DHSA
\citep{xionglong}, and Quest applied to prefill \citep{tang2024quest}.
Decoding is measured on 100 PG19 prompts of 128K tokens \citep{rae2020compressive},
each generating 128 tokens greedily at batch size 1; baselines keep the full
cache on the GPU, offload it naively to CPU memory, or offload it with InfLLM
\citep{xiao2024infllm} or Quest.

\paragraph{Metrics.}
TTFT runs from the moment the token IDs are on the GPU until the first
generated token is synchronized, and includes tree construction, bounds,
routing, repair, prefill, and the first decoding step, but not tokenization,
model loading, or compilation.  We measure it on the 500 RULER-48K inputs at
batch size 1 after 20 warm-up runs, take the median of three repetitions per
input, and report the speedup as the ratio of the median TTFT of
FlashAttention-2 to that of each method.  Decoding throughput excludes TTFT.
Certificate statistics use units of one prompt, layer, key--value head, and
query block; a unit reaches the target only if all 64 of its query rows
retain at least $\tau$ of their mass.  The oracle selects, by exact 0--1
integer programming on dense attention weights, a tile set shared by the
whole query block; independent per-row top-$k$ would be a looser upper
bound.

\subsection{Main Results}
\label{sec:main}

Table~\ref{tab:main} separates the two modes.  At the shared 12.5\% token
cap, budget mode is the most accurate fixed-budget method on LongBench and
RULER-48K, improving on DHSA by 0.1 and 1.3 points, and it trails DHSA by
0.5 points on needle retrieval (98.5 vs.\ 99.0).  It is also the slowest of
them ($1.48\times$ against $1.74\times$ for DHSA and $2.05\times$ for
block-sparse attention) because of the search overhead.  Block-sparse
attention and MInference are the fastest but lose 32.1 and 11.0 RULER-48K
points to dense attention.  With the target $\tau=0.80$, certified \method
guarantees every row and stays within 0.1 LongBench and 0.3 RULER points of
dense attention, with perfect needle retrieval, but reaching the
certificate requires computing 94.0\% of the query--key pairs, so its TTFT is
$0.74\times$ that of dense attention, that is, slower.

The pattern holds across lengths and models (Appendix~\ref{app:results}).  On
RULER from 4K to 48K, budget mode exceeds DHSA at every length, by 0.9 to 2.3
points, and certified \method stays within 0.4 points of dense attention.  On
Qwen2.5-3B, budget mode improves on DHSA by 0.1 LongBench and 1.3 RULER-32K
points at $1.35\times$ against $1.75\times$, and certified \method stays
within 0.4 points of dense attention at 95.0\% density and $0.66\times$.  The
gap between the two modes is the price of a worst-case guarantee, which
Section~\ref{sec:tight} traces to the looseness of the bounds rather than to
the selection.

\subsection{Certificate Tightness}
\label{sec:tight}

\begin{figure}[t]
\centering
\includegraphics[width=\columnwidth]{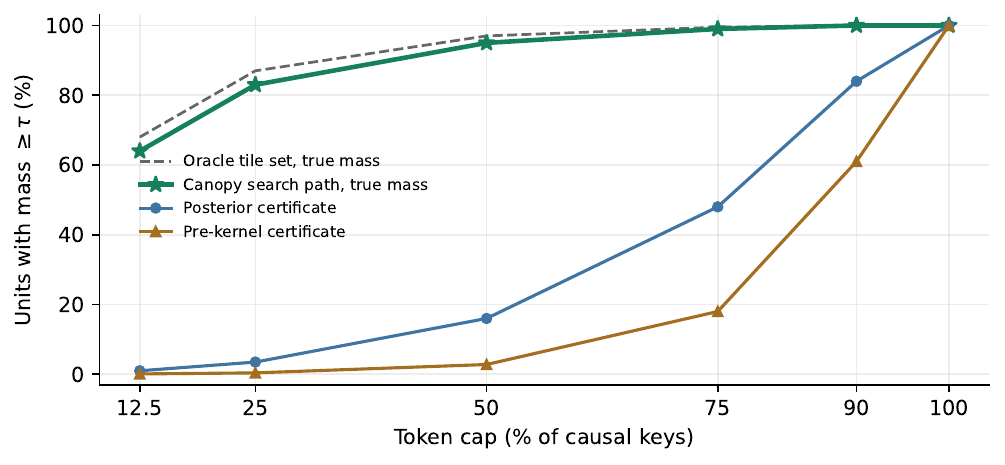}
\caption{Percentage of units whose retained mass reaches $\tau=0.80$ as the
token cap grows: true mass for the oracle tile set and for the
\method search path, and certified mass before and after the kernel.  A unit
is one query block of one key--value head and layer, and it counts only if
all 64 rows reach $\tau$.}
\label{fig:tight}
\end{figure}

\begin{table}[t]
\centering
\small
\setlength{\tabcolsep}{4pt}
\begin{tabular}{@{}lccc@{}}
\toprule
Operating point & True & Block cert. & Posterior cert. \\
\midrule
Budget mode, 25\% cap & 0.91 & 0.02 & 0.18 \\
Certified stopping point & 0.97 & 0.81 & 0.93 \\
\bottomrule
\end{tabular}
\caption{Mean true retained mass and block-level and posterior certificates
on RULER-48K, for budget mode with a 25\% tile cap before repair and for the
final certified stopping point.}
\label{tab:points}
\end{table}

Figure~\ref{fig:tight} shows that the selection itself is close to optimal
but the certificates are not (values in Table~\ref{tab:cap}).  Following the
search path, 83\% of units already retain at least $\tau$ of their mass in
all 64 rows at a 25\% token cap, within 4 points of the oracle tile set at
every cap.
The certificates lag far behind: at a 25\% cap, 0.4\% of units are certified
before the kernel and 3.5\% after it, and at a 50\% cap, 2.8\% and 16.0\%.
Only at a 90\% cap are most units certified (61\% and 84\%).
Table~\ref{tab:points} shows the same gap in mean values on RULER-48K: in
budget mode with a 25\% tile cap and before repair, the true retained mass is
0.91, but the block certificate is 0.02
and the posterior certificate 0.18.  At the stopping point of \method, the
posterior certificate (0.93) nearly matches the true mass (0.97), while the
block certificate (0.81) remains loose.

This is the behavior Proposition~\ref{prop:tight} predicts when node widths
are large: the certified loss can exceed the true loss by a factor
$e^{W_S+W_U}$, and ball and channel bounds over 128-dimensional keys remain
wide even at the tile level.  The posterior certificate removes the factor
for the selected mass, which is why it is consistently tighter; the remaining
looseness comes from the frontier bounds.

\subsection{Decoding with an Offloaded Cache}
\label{sec:decode-results}

Table~\ref{tab:decode} reports decoding at 128K tokens, where the full cache
does not fit on the GPU.  With the certified target, \method transfers 91\%
of the cache per step on average and decodes 2.0 tokens per second,
$1.5\times$ faster than naive offloading but $2.6\times$ slower than InfLLM
and $3.3\times$ slower than Quest, which transfer 28\% and 25\% without a
guarantee.  Decoding is transfer-bound, so the looseness of the certificate
translates directly into transferred bytes; \method also uses 0.5--1.0GB more
GPU memory than InfLLM and Quest for its sketches and tile cache.

\begin{table}[t]
\centering
\small
\setlength{\tabcolsep}{3pt}
\begin{tabular}{@{}lccc@{}}
\toprule
Scheme & GPU mem. & Tokens/s$\uparrow$ & CPU$\to$GPU \\
\midrule
Full GPU cache & OOM & -- & 0\% \\
Naive CPU offload & 7.0GB & 1.3 & 100\% \\
InfLLM & 8.5GB & 5.2 & 28\% \\
Quest & 8.0GB & \textbf{6.5} & 25\% \\
\method, $\tau=0.80$ & 9.0GB & 2.0 & 91\% \\
\bottomrule
\end{tabular}
\caption{Decoding on 128K-token PG19 prompts.  CPU$\to$GPU is the mean share
of the key--value cache transferred per step; throughput excludes TTFT.}
\label{tab:decode}
\end{table}

\subsection{Ablations}
\label{sec:ablation}

\begin{table}[t]
\centering
\small
\setlength{\tabcolsep}{4pt}
\begin{tabular}{@{}lcc@{}}
\toprule
Variant & Density (\%)$\downarrow$ & TTFT speedup$\uparrow$ \\
\midrule
\method & 94 & $\mathbf{0.74\times}$ \\
$-$ channel-range bound & 98 & $0.68\times$ \\
$-$ ball bound & 97 & $0.69\times$ \\
Fixed chunks as roots & 95 & $0.72\times$ \\
32-token leaves & \textbf{89} & $0.70\times$ \\
$-$ posterior certificate & 100 & $0.64\times$ \\
\bottomrule
\end{tabular}
\caption{Ablations of certified mode at $\tau=0.80$ on RULER-48K with
Llama-3.1-8B.  Density is the final share of query--key pairs computed to
reach the certificate.}
\label{tab:ablation}
\end{table}

Table~\ref{tab:ablation} varies one component at a time.  The posterior
certificate matters most: without it, the block certificate is not reached
before every tile is selected, so all pairs are computed and TTFT drops to
$0.64\times$.  The two bounds are complementary, and removing either one
raises the density to 97--98\%.  Semantic roots lower the density by one
point relative to fixed chunks.  Halving the leaves to 32 tokens tightens the
bounds enough to reduce the density to 89\%, but the larger tree makes the
search slower ($0.70\times$).

\section{Related Work}

\paragraph{Dynamic sparse prefill.}
MInference selects one of three structured patterns per head and estimates
its indices online \citep{jiang2024minference}, and block-sparse attention
selects fixed-size blocks \citep{hanlab2024blocksparse}.  SeerAttention
learns a block-level gate \citep{gao2024seerattention}, FlexPrefill chooses
patterns and budgets per input from cumulative attention
\citep{lai2025flexprefill}, and XAttention scores blocks by antidiagonal sums
\citep{xu2025xattention}.  DHSA aligns chunks with content through a learned
boundary predictor and routes with length-normalized chunk scores under a
fixed token budget \citep{xionglong}.  \method keeps these semantic chunks as
roots, replaces point scores with two-sided bounds, and replaces the fixed
budget with a certified mass target.

\paragraph{Trainable sparse attention.}
Sparse Transformers, Longformer, and BigBird train models with local,
global, and strided patterns
\citep{child2019generating,beltagy2020longformer,zaheer2020big}.  Native
Sparse Attention combines compressed, selected, and sliding-window branches
trained end to end \citep{yuan2025nsa}, and MoBA routes queries to key
blocks with a learned gate \citep{lu2025moba}.  These methods change
training, whereas \method keeps the backbone frozen.

\paragraph{Decode-time cache selection and offloading.}
StreamingLLM keeps sinks and recent tokens \citep{xiao2023efficient}, H2O and
SnapKV keep heavy hitters or observation-window selections
\citep{zhang2023h2o,li2024snapkv}, and DuoAttention keeps the full cache only
for retrieval heads \citep{xiao2024duoattention}.  Quest bounds query--key
scores of fixed pages with channel-wise minima and maxima and loads the
top pages \citep{tang2024quest}.  InfLLM offloads memory units represented by
selected tokens to CPU \citep{xiao2024infllm}, ShadowKV keeps low-rank keys on
the GPU and offloads values \citep{sun2025shadowkv}, RetrievalAttention and
MagicPIG retrieve or sample keys from CPU memory
\citep{liu2024retrievalattention,chen2025magicpig}, and InfiniGen prefetches
predicted entries \citep{lee2024infinigen}.  \method differs in bounding the
mass from both sides, which certifies how much attention is retained, and in
using one semantic tree for both prefill and decoding.

\paragraph{Bound-based search.}
Tree structures with ball and cone bounds accelerate maximum inner-product
search \citep{ram2012mips}.  \method bounds sums of exponentials rather than
a single maximum, because softmax mass, not the top score, determines the
attention error, and it couples these bounds with the exact normalizers of
the online softmax \citep{milakov2018online} to certify each row.

\section{Conclusion}

\method replaces point scores for semantic chunks with two-sided mass bounds
over a coarse-to-fine tree of keys.  Guided by these bounds, the search opens
chunks that hide a decisive key and selects chunks that are uniformly
relevant, which makes budget mode the most accurate fixed-budget method in
our experiments on two models and all RULER lengths.  The same bounds
support a certified mode that guarantees the retained mass of every query;
its current cost, close to dense attention, comes from the looseness of
geometric bounds over high-dimensional keys rather than from the selection,
and the posterior certificate shows that exact normalizers recover much of
the gap.  Tighter frontier bounds are therefore the key to affordable
guarantees in both prefill and decoding.

\section*{Limitations}

Budget mode trades some speed for accuracy, because the bound-guided search
costs more than pooled scoring; fusing the search with the sparse kernel is
the most direct way to close this gap.  Certified mode suits applications
that need a per-row guarantee, and its cost falls as the bounds tighten, for
example with low-rank or learned sketches; the same tightening would reduce
the cache transfers of certified decoding.  The certificate bounds the
retained mass of each attention row, and linking it to end-to-end quality is
a natural next step.

\bibliography{refs}

@article{child2019generating,
  title={Generating long sequences with sparse transformers},
  author={Child, Rewon},
  journal={arXiv preprint arXiv:1904.10509},
  year={2019}
}

@article{beltagy2020longformer,
  title={Longformer: The long-document transformer},
  author={Beltagy, Iz and Peters, Matthew E and Cohan, Arman},
  journal={arXiv preprint arXiv:2004.05150},
  year={2020}
}

@article{zaheer2020big,
  title={Big bird: Transformers for longer sequences},
  author={Zaheer, Manzil and Guruganesh, Guru and Dubey, Kumar Avinava and Ainslie, Joshua and Alberti, Chris and Ontanon, Santiago and Pham, Philip and Ravula, Anirudh and Wang, Qifan and Yang, Li and others},
  journal={Advances in neural information processing systems},
  volume={33},
  pages={17283--17297},
  year={2020}
}

@article{jiang2024minference,
  title={Minference 1.0: Accelerating pre-filling for long-context llms via dynamic sparse attention},
  author={Jiang, Huiqiang and Li, Yucheng and Zhang, Chengruidong and Wu, Qianhui and Luo, Xufang and Ahn, Surin and Han, Zhenhua and Abdi, Amir and Li, Dongsheng and Lin, Chin-Yew and others},
  journal={Advances in Neural Information Processing Systems},
  volume={37},
  pages={52481--52515},
  year={2024}
}

@article{zhang2023h2o,
  title={H2o: Heavy-hitter oracle for efficient generative inference of large language models},
  author={Zhang, Zhenyu and Sheng, Ying and Zhou, Tianyi and Chen, Tianlong and Zheng, Lianmin and Cai, Ruisi and Song, Zhao and Tian, Yuandong and R{\'e}, Christopher and Barrett, Clark and others},
  journal={Advances in Neural Information Processing Systems},
  volume={36},
  pages={34661--34710},
  year={2023}
}

@inproceedings{xiao2023efficient,
  title={Efficient Streaming Language Models with Attention Sinks},
  author={Xiao, Guangxuan and Tian, Yuandong and Chen, Beidi and Han, Song and Lewis, Mike},
  booktitle={The Twelfth International Conference on Learning Representations},
  year={2024}
}

@inproceedings{bai2023longbench,
    title = "{L}ong{B}ench: A Bilingual, Multitask Benchmark for Long Context Understanding",
    author = "Bai, Yushi  and
      Lv, Xin  and
      Zhang, Jiajie  and
      Lyu, Hongchang  and
      Tang, Jiankai  and
      Huang, Zhidian  and
      Du, Zhengxiao  and
      Liu, Xiao  and
      Zeng, Aohan  and
      Hou, Lei  and
      Dong, Yuxiao  and
      Tang, Jie  and
      Li, Juanzi",
    booktitle = "Proceedings of the 62nd Annual Meeting of the Association for Computational Linguistics (Volume 1: Long Papers)",
    month = aug,
    year = "2024",
    address = "Bangkok, Thailand",
    publisher = "Association for Computational Linguistics",
    pages = "3119--3137"
}

@misc{hanlab2024blocksparse,
  author       = {Guo, Junxian and Tang, Haotian and Yang, Shang and Zhang, Zhekai and Liu, Zhijian and Han, Song},
  title        = {{Block Sparse Attention}},
  year         = {2024},
  publisher    = {GitHub},
  journal      = {GitHub repository},
  howpublished = {\url{https://github.com/mit-han-lab/Block-Sparse-Attention}}
}

@article{dao2022flashattention,
  title={Flashattention: Fast and memory-efficient exact attention with io-awareness},
  author={Dao, Tri and Fu, Dan and Ermon, Stefano and Rudra, Atri and R{\'e}, Christopher},
  journal={Advances in neural information processing systems},
  volume={35},
  pages={16344--16359},
  year={2022}
}

@article{li2024snapkv,
  title={Snapkv: Llm knows what you are looking for before generation},
  author={Li, Yuhong and Huang, Yingbing and Yang, Bowen and Venkitesh, Bharat and Locatelli, Acyr and Ye, Hanchen and Cai, Tianle and Lewis, Patrick and Chen, Deming},
  journal={Advances in Neural Information Processing Systems},
  volume={37},
  pages={22947--22970},
  year={2024}
}

@inproceedings{tang2024quest,
  title={QUEST: Query-Aware Sparsity for Efficient Long-Context LLM Inference},
  author={Tang, Jiaming and Zhao, Yilong and Zhu, Kan and Xiao, Guangxuan and Kasikci, Baris and Han, Song},
  booktitle={Forty-first International Conference on Machine Learning},
  year={2024}
}

@article{gao2024seerattention,
  title={Seerattention: Learning intrinsic sparse attention in your llms},
  author={Gao, Yizhao and Zeng, Zhichen and Du, Dayou and Cao, Shijie and Zhou, Peiyuan and Qi, Jiaxing and Lai, Junjie and So, Hayden Kwok-Hay and Cao, Ting and Yang, Fan and others},
  journal={arXiv preprint arXiv:2410.13276},
  year={2024}
}

@inproceedings{xiao2024duoattention,
  title={DuoAttention: Efficient Long-Context LLM Inference with Retrieval and Streaming Heads},
  author={Xiao, Guangxuan and Tang, Jiaming and Zuo, Jingwei and Yang, Shang and Tang, Haotian and Fu, Yao and Han, Song and others},
  booktitle={The Thirteenth International Conference on Learning Representations},
  year={2025}
}

@inproceedings{hsiehruler,
  title={RULER: What’s the Real Context Size of Your Long-Context Language Models?},
  author={Hsieh, Cheng-Ping and Sun, Simeng and Kriman, Samuel and Acharya, Shantanu and Rekesh, Dima and Jia, Fei and Ginsburg, Boris},
  booktitle={First Conference on Language Modeling},
  year={2024}
}

@inproceedings{xionglong,
  title={Long-Context Modeling with Dynamic Hierarchical Sparse Attention for Memory-Constrained LLM Inference},
  author={Xiong, Siheng and Zou, Joe and Fekri, Faramarz and Cho, Yae Jee},
  booktitle={Forty-third International Conference on Machine Learning}
}

@inproceedings{dao2024flashattention2,
  title = {{FlashAttention-2}: Faster Attention with Better Parallelism and Work Partitioning},
  author = {Dao, Tri},
  booktitle = {International Conference on Learning Representations},
  year = {2024}
}

@inproceedings{xiao2024infllm,
  title = {{InfLLM}: Training-Free Long-Context Extrapolation for {LLMs} with an Efficient Context Memory},
  author = {Xiao, Chaojun and Zhang, Pengle and Han, Xu and Xiao, Guangxuan and Lin, Yankai and Zhang, Zhengyan and Liu, Zhiyuan and Sun, Maosong},
  booktitle = {Advances in Neural Information Processing Systems},
  year = {2024}
}

@inproceedings{sun2025shadowkv,
  title = {{ShadowKV}: {KV} Cache in Shadows for High-Throughput Long-Context {LLM} Inference},
  author = {Sun, Hanshi and Chang, Li-Wen and Bao, Wenlei and Zheng, Size and Zheng, Ningxin and Liu, Xin and Dong, Harry and Chi, Yuejie and Chen, Beidi},
  booktitle = {International Conference on Machine Learning},
  year = {2025}
}

@article{liu2024retrievalattention,
  title = {{RetrievalAttention}: Accelerating Long-Context {LLM} Inference via Vector Retrieval},
  author = {Liu, Di and Chen, Meng and Lu, Baotong and Jiang, Huiqiang and Han, Zhenhua and Zhang, Qianxi and others},
  journal = {arXiv preprint arXiv:2409.10516},
  year = {2024}
}

@inproceedings{chen2025magicpig,
  title = {{MagicPIG}: {LSH} Sampling for Efficient {LLM} Generation},
  author = {Chen, Zhuoming and Sadhukhan, Ranajoy and Ye, Zihao and Zhou, Yang and Zhang, Jianyu and Nolte, Niklas and others},
  booktitle = {International Conference on Learning Representations},
  year = {2025}
}

@inproceedings{lee2024infinigen,
  title = {{InfiniGen}: Efficient Generative Inference of Large Language Models with Dynamic {KV} Cache Management},
  author = {Lee, Wonbeom and Lee, Jungi and Seo, Junghwan and Sim, Jaewoong},
  booktitle = {18th USENIX Symposium on Operating Systems Design and Implementation},
  year = {2024}
}

@inproceedings{yuan2025nsa,
  title = {Native Sparse Attention: Hardware-Aligned and Natively Trainable Sparse Attention},
  author = {Yuan, Jingyang and Gao, Huazuo and Dai, Damai and Luo, Junyu and Zhao, Liang and Zhang, Zhengyan and others},
  booktitle = {Proceedings of the 63rd Annual Meeting of the Association for Computational Linguistics},
  year = {2025}
}

@article{lu2025moba,
  title = {{MoBA}: Mixture of Block Attention for Long-Context {LLMs}},
  author = {Lu, Enzhe and Jiang, Zhejun and Liu, Jingyuan and Du, Yulun and Jiang, Tao and Hong, Chao and others},
  journal = {arXiv preprint arXiv:2502.13189},
  year = {2025}
}

@inproceedings{ram2012mips,
  title = {Maximum Inner-Product Search Using Cone Trees},
  author = {Ram, Parikshit and Gray, Alexander G.},
  booktitle = {Proceedings of the 18th ACM SIGKDD International Conference on Knowledge Discovery and Data Mining},
  year = {2012}
}

@inproceedings{lai2025flexprefill,
  title = {{FlexPrefill}: A Context-Aware Sparse Attention Mechanism for Efficient Long-Sequence Inference},
  author = {Lai, Xunhao and Lu, Jianqiao and Luo, Yao and Ma, Yiyuan and Zhou, Xun},
  booktitle = {International Conference on Learning Representations},
  year = {2025}
}

@inproceedings{xu2025xattention,
  title = {{XAttention}: Block Sparse Attention with Antidiagonal Scoring},
  author = {Xu, Ruyi and Xiao, Guangxuan and Huang, Haofeng and Guo, Junxian and Han, Song},
  booktitle = {International Conference on Machine Learning},
  year = {2025}
}

@article{milakov2018online,
  title = {Online Normalizer Calculation for Softmax},
  author = {Milakov, Maxim and Gimelshein, Natalia},
  journal = {arXiv preprint arXiv:1805.02867},
  year = {2018}
}

@article{dubey2024llama,
  title={The {Llama} 3 Herd of Models},
  author={Dubey, Abhimanyu and Jauhri, Abhinav and Pandey, Abhinav and Kadian, Abhishek and Al-Dahle, Ahmad and Letman, Aiesha and Mathur, Akhil and Schelten, Alan and Yang, Amy and Fan, Angela and others},
  journal={arXiv preprint arXiv:2407.21783},
  year={2024}
}

@article{qwen2.5,
  title={{Qwen2.5} Technical Report},
  author={Yang, An and Yang, Baosong and Zhang, Beichen and Hui, Binyuan and Zheng, Bo and Yu, Bowen and Li, Chengyuan and Liu, Dayiheng and Huang, Fei and Wei, Haoran and others},
  journal={arXiv preprint arXiv:2412.15115},
  year={2024}
}

@inproceedings{rae2020compressive,
  title = {Compressive Transformers for Long-Range Sequence Modelling},
  author = {Rae, Jack W. and Potapenko, Anna and Jayakumar, Siddhant M. and Hillier, Chloe and Lillicrap, Timothy P.},
  booktitle = {International Conference on Learning Representations},
  year = {2020}
}

@misc{kamradt2023needle,
  title = {Needle In A Haystack: Pressure Testing {LLMs}},
  author = {Kamradt, Greg},
  howpublished = {\url{https://github.com/gkamradt/LLMTest_NeedleInAHaystack}},
  year = {2023}
}

\newpage
\appendix

\section{Proofs}
\label{app:proofs}

\paragraph{Proposition~\ref{prop:sound}.}
By Equation~\ref{eq:zbounds}, $\Zlo_v\leq Z_i(K_v)\leq\Zup_v$ for every node
and every query of the block.  The causal keys of query $i$ are partitioned
into the keys of $S$, the keys of $U$, and the causal keys $D_i$ of the
diagonal tile, so with $a=Z_i(S)$, $b=Z_i(U)$, and $c=Z_i(D_i)$,
\begin{align*}
  m_i(R_i)&=\frac{a+c}{a+b+c}\geq\frac{a}{a+b}\\
  &\geq\frac{\Zlo(S)}{\Zlo(S)+\Zup(U)} .
\end{align*}
The first inequality holds because adding $c\geq0$ to the numerator and
denominator of a fraction at most one does not decrease it, and the second
because $a/(a+b)$ increases in $a$ and decreases in $b$.  For
$\Lambda_i$, the numerator is the exact $Z_i(R_i)$ and each term of the
denominator sum is an upper bound on $Z_i(K_v)$, since $u_{i,v}$ bounds the
scores of query $i$ against the keys of $v$.

\paragraph{Proposition~\ref{prop:mono}.}
Because the interval of a child is intersected with that of its parent,
$u_{\text{child}}\leq u_v$ and $\ell_{\text{child}}\geq\ell_v$, and the sizes
of the children sum to $n_v$.  Refining $v$ therefore replaces $\Zup_v$ in
$\Zup(U)$ by a sum of at most $\Zup_v$, which does not decrease $\Lambda$.
Selecting $v$ changes $\Lambda=A/(A+B)$, with $A=\Zlo(S)$ and $B=\Zup(U)$, to
$(A+a)/(A+a+B-b)$ with $a=\Zlo_v\leq b=\Zup_v$, and
\[
  (A+a)(A+B)-A(A+a+B-b)=aB+Ab\geq0 .
\]
Each node is refined at most once and selected at most once, which bounds
the number of steps by twice the number of nodes.  When every leaf is
selected, $U=\emptyset$ and $\Lambda=1$.

\paragraph{Proposition~\ref{prop:tight}.}
For a node with width $w_v=u_v-\ell_v$, Equation~\ref{eq:zbounds} gives
$\Zlo_v=\Zup_ve^{-w_v}\geq Z_i(K_v)e^{-w_v}$ and
$\Zup_v=\Zlo_ve^{w_v}\leq Z_i(K_v)e^{w_v}$.  Summing over $S$ and $U$,
$\Zlo(S)\geq ae^{-W_S}$ and $\Zup(U)\leq be^{W_U}$ with $a=Z_i(S)$ and
$b=Z_i(U)$, so
with $W=W_S+W_U$,
\begin{align*}
  \Lambda&\geq\frac{ae^{-W_S}}{ae^{-W_S}+be^{W_U}}
  =\frac{a}{a+be^{W}}\\
  &=\frac{\tilde m_i}{\tilde m_i+(1-\tilde m_i)e^{W}} .
\end{align*}
The loss bound follows from
$1-\Lambda\leq(1-\tilde m_i)e^{W}/(\tilde m_i+(1-\tilde m_i)e^{W})$ and
$\tilde m_i+(1-\tilde m_i)e^W\geq\tilde m_i$.

\paragraph{Width bound.}
The ball interval has width $2\rho_v/\sqrt d$, and intersecting it with the
channel and parent intervals can only shrink it, so
$u_v-\ell_v\leq2\rho_v/\sqrt d$.

\section{Worked Example}
\label{app:example}

Figure~\ref{fig:overview} uses 32 key tiles, mass bounds in arbitrary units,
and target $\tau=0.80$.  The sink tile has bounds $[10,14]$ and the two local
tiles $[14,18]$, so initially $\Zlo(S)=24$.  The frontier holds four
low-mass nodes with bounds $[0.5,2]$ each, $C_2=[3,40]$, and $C_4=[38,52]$,
so $\Zup(U)=98$ and $\Lambda=24/122=0.20$.
\begin{enumerate}[leftmargin=*,nosep]
  \item $C_4$ has the largest upper bound and is tight, so it is selected:
  $\Lambda=62/(62+46)=0.57$.
  \item $C_2$ is loose and is refined into a half with bounds $[0.5,2]$ and a
  half with bounds $[4,30]$: $\Lambda=62/(62+38)=0.62$.
  \item The second half is refined into its four tiles, with upper bounds
  1.0, 9, 0.8, and 0.6: $\Lambda=62/(62+19.4)=0.76$.
  \item The tile with bounds $[6,9]$ is a leaf and is selected:
  $\Lambda=68/(68+10.4)=0.87\geq\tau$.
\end{enumerate}
The block computes 14 of its 32 tiles: the sink, two local tiles, the ten
tiles of $C_4$, and one tile of $C_2$.  In the example, the exact masses of
the selected nodes are 12, 16, 41, and 7, each within its bounds, so the
kernel returns $Z(R)=76$ and the a posteriori certificate is
$76/(76+10.4)=0.88$.  The skipped nodes have true mass 5.5 in total, and the
true retained mass is $76/81.5=0.93$.  A pooled score for $C_2$ would average
the decisive tile with seven weak ones, whereas its bounds $[3,40]$ flag it
for refinement.

\section{Additional Results}
\label{app:results}

This section collects the values behind Figure~\ref{fig:tight} and the
per-length and per-model results summarized in Section~\ref{sec:main}.
Table~\ref{tab:cap} lists, for each token cap, the percentage of units whose
true or certified retained mass reaches $\tau=0.80$ in all rows.
Table~\ref{tab:ruler-length} reports RULER accuracy of Llama-3.1-8B from 4K
to 48K tokens: budget mode exceeds DHSA at every length, and certified mode
stays within 0.4 points of dense attention.  Table~\ref{tab:qwen} reports the
same comparison on Qwen2.5-3B, where the two modes behave as on Llama-3.1-8B.

\begin{table}[t]
\centering
\small
\setlength{\tabcolsep}{3.5pt}
\begin{tabular}{@{}rcccc@{}}
\toprule
& \multicolumn{2}{c}{True mass $\geq\tau$} & \multicolumn{2}{c}{Certified} \\
\cmidrule(lr){2-3}\cmidrule(lr){4-5}
Token cap & Oracle & Search path & Pre-kernel & Posterior \\
\midrule
12.5\% & 68.0 & 64.0 & 0.1 & 1.0 \\
25\% & 87.0 & 83.0 & 0.4 & 3.5 \\
50\% & 97.0 & 95.0 & 2.8 & 16.0 \\
75\% & 99.5 & 99.0 & 18.0 & 48.0 \\
90\% & 100.0 & 100.0 & 61.0 & 84.0 \\
100\% & 100.0 & 100.0 & 100.0 & 100.0 \\
\bottomrule
\end{tabular}
\caption{Percentage of units whose true or certified retained mass reaches
$\tau=0.80$ in all rows, the values behind Figure~\ref{fig:tight}.}
\label{tab:cap}
\end{table}

\begin{table}[t]
\centering
\small
\setlength{\tabcolsep}{3pt}
\begin{tabular}{@{}lccccc@{}}
\toprule
Method & 4K & 8K & 16K & 32K & 48K \\
\midrule
Dense & 95.8 & 93.8 & 93.2 & 81.5 & 75.2 \\
Block-sparse & 60.3 & 65.4 & 69.3 & 53.0 & 43.1 \\
MInference & 91.7 & 88.4 & 88.6 & 74.7 & 64.2 \\
DHSA & 92.1 & 88.5 & 88.7 & 76.2 & 71.5 \\
Quest (prefill) & 87.7 & 86.0 & 87.2 & 73.9 & 68.2 \\
\method, budget & 93.0 & 90.2 & 90.5 & 78.5 & 72.8 \\
\method, certified & \textbf{95.6} & \textbf{93.5} & \textbf{92.8} & \textbf{81.2} & \textbf{74.9} \\
\bottomrule
\end{tabular}
\caption{RULER accuracy of Llama-3.1-8B (4-bit) by context length.  Bold
marks the best sparse method.}
\label{tab:ruler-length}
\end{table}

\begin{table}[t]
\centering
\small
\setlength{\tabcolsep}{2.5pt}
\begin{tabular}{@{}lcccc@{}}
\toprule
Method & LongB. & RULER-32K & Density & Speedup \\
\midrule
Dense & 26.0 & 75.0 & 100.0 & $1.00\times$ \\
Block-sparse & 20.6 & 55.0 & 12.5 & $\mathbf{2.12\times}$ \\
MInference & 21.1 & 68.0 & 12.5 & $1.90\times$ \\
DHSA & 25.3 & 71.5 & 12.5 & $1.75\times$ \\
Quest (prefill) & 24.4 & 69.8 & 12.5 & $1.50\times$ \\
\method, budget & 25.4 & 72.8 & 12.5 & $1.35\times$ \\
\method, cert. & \textbf{25.9} & \textbf{74.6} & 95.0 & $0.66\times$ \\
\bottomrule
\end{tabular}
\caption{Prefill results on Qwen2.5-3B (BF16).  LongB.\ is LongBench,
density is in \%, and bold
marks the best sparse method in each column with a preferred direction.}
\label{tab:qwen}
\end{table}

\section{Bound Computation}
\label{app:bounds}

For query block $B$ and node $v$, the ball interval for $q^\top k$ is
$\mu_B^\top\mu_v\pm\rho_v$ with $\rho_v$ from Equation~\ref{eq:rho}.  The
channel interval is $[\sum_c\lambda_c,\sum_c\upsilon_c]$, where $\lambda_c$
and $\upsilon_c$ are the minimum and maximum of $a_{B,c}\alpha_{v,c}$,
$a_{B,c}\beta_{v,c}$, $b_{B,c}\alpha_{v,c}$, and $b_{B,c}\beta_{v,c}$.  The
score interval $[\ell_v,u_v]$ is the intersection of both intervals and of
the parent interval, divided by $\sqrt d$.  Mass bounds are stored as
$\log\Zlo_v=\log n_v+\ell_v$ and $\log\Zup_v=\log n_v+u_v$, and sums are
accumulated with log-sum-exp.  During decoding, the query is a single vector
$q$, so the ball interval becomes $q^\top\mu_v\pm\lVert q\rVert r_v$ and the
channel interval uses $q_c\alpha_{v,c}$ and $q_c\beta_{v,c}$.  The per-row
bounds $u_{i,v}$ of Equation~\ref{eq:post} are computed in the same way with
$q_i$.  Under grouped-query attention, the key sketches of a key--value head
serve all of its query heads, and each query head has its own block sketch.

\section{Decoding Cache Management}
\label{app:decode}

The GPU holds, per layer and key--value head, the sketches of all tree
nodes, the tail tile of the most recent tokens, and a cache of recently used
tiles; all key--value tiles reside in pinned CPU memory.  At each step, the
search for a layer starts from the frontier of the previous step, recomputes
bounds with the new query, and continues until $\Lambda\geq\tau$.  The
selected tiles missing from the GPU cache are transferred as one batched
copy, and the attention over resident tiles starts while the transfer is in
flight; the online softmax merges the two parts.  When the tail tile fills,
its sketch is computed, it is written to CPU memory, and it becomes a leaf
of the last root, or the first leaf of a new root when the boundary predictor
marks a boundary; the sketches of its ancestors are updated with the merged
mean and channel range and with the radius bound
$\max_c(\lVert\mu_c-\mu\rVert+r_c)$ over their children $c$, which remains a
valid upper bound on the radius.

\end{document}